\documentclass[10pt,twocolumn,letterpaper]{article}
\usepackage[pagenumbers]{cvpr}
\usepackage{xurl}
\definecolor{cvprblue}{rgb}{0.21,0.49,0.74}
\usepackage[hyperfootnotes=false,pagebackref,breaklinks,colorlinks,allcolors=cvprblue]{hyperref}
\hypersetup{
  pdftitle={ViPAIR: Reading Between Views for Attribute\textendash{}Object Assignment},
  pdfauthor={Junhan Zhou, Leilei Deng, Rui Zheng},
  pdfsubject={Attribute-object assignment with frozen vision-language encoders},
  pdfdisplaydoctitle=true
}
\title{ViPAIR: Reading Between Views for Attribute--Object Assignment}
\author{Junhan Zhou\qquad Leilei Deng\qquad Rui Zheng}
\begin{document}
\AddToHookNext{shipout/background}{\put(\dimexpr1in+\oddsidemargin\relax,-1in){\vbox{
  \hbox{\includegraphics{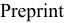}}
  \kern 2.5pt
  \hrule height 0.4pt width \textwidth
}}}
\maketitle
\begingroup
  \renewcommand{\thefootnote}{}
  \footnotetext{Beihang University}
\endgroup
\pdfbookmark[1]{Abstract}{abstract}
\begin{abstract}
Vision--language models can recognize the attributes and objects in an image yet struggle to determine which attribute belongs to which object. Peak-based local matching scores an attribute--object pair by its strongest joint local response, leaving open whether the two concepts co-vary across views. We show that this cross-view association helps distinguish competing attribute assignments. We introduce ViPAIR, a training-free method that independently measures attribute and object responses with a frozen vision--language encoder over the same set of multiscale crops. ViPAIR standardizes each concept's response vector across views and scores each candidate assignment by summing the Pearson correlations of its paired concepts. On 500 held-out ARO image groups, ViPAIR achieves 84.8\% accuracy with CLIP-B/32 and 270 crops, compared with 76.2\% for standardized joint-peak matching. This 8.6-percentage-point gain isolates the effect of the aggregation rule by holding prompts, crops, and standardization fixed. On SugarCrepe, the complete ViPAIR pipeline improves over phrase-maximum matching by 3.46 percentage points across all 664 attribute-swap pairs. These results show that cross-view response associations provide evidence for attribute--object assignment in frozen vision--language models.
\end{abstract}

\begingroup
  \clubpenalties 2 10000 0\relax
  \section{Introduction}
\begin{figure}[!t]
\centering\includegraphics[width=\columnwidth]{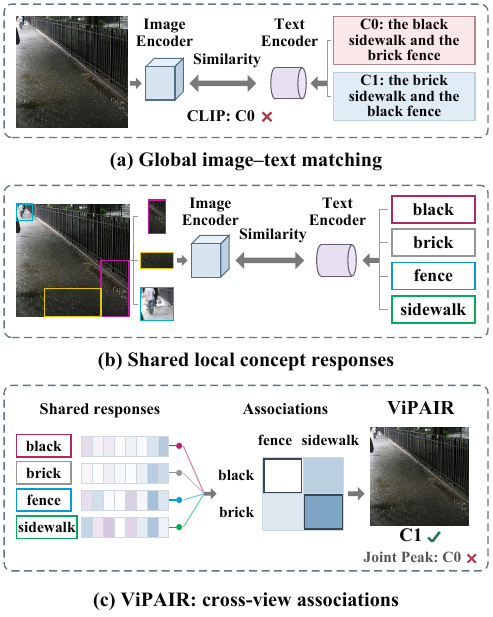}
\caption{\textbf{Shared local evidence for attribute assignment.} C1 is the benchmark answer for this ARO image. (a) Global CLIP matches the full image with complete captions and incorrectly selects C0. (b) Frozen CLIP-B/32 measures four independent concepts over 270 shared multiscale views; three sampled regions are shown. (c) Response strips show eight evenly spaced view indices (blue/purple: positive/negative standardized response). The association matrix uses all 270 views (darker blue: higher Pearson correlation); outlines mark the edges in C1. ViPAIR selects C1; standardized Joint Peak selects C0 from the same responses. We selected this example post hoc for attribute visibility from cases
where ViPAIR chose the benchmark caption but Global CLIP and
standardized Joint Peak chose the alternative.
Photo adapted from \href{https://www.flickr.com/photos/edenpictures/6086445865/}{\emph{Hurricane Sidewalk}}
by Eden, Janine and Jim (\href{https://creativecommons.org/licenses/by/2.0/}{CC BY 2.0}).
We resized, cropped, and annotated the image.}
\label{fig:problem}
\end{figure}
\begingroup\widowpenalty=10000\relax
Recognizing the attributes and objects in an image is not sufficient to determine which attribute belongs to which object. A red square beside a blue circle contains the same atomic concepts as a blue square beside a red circle, but their assignments differ. Resolving this distinction is a basic requirement of compositional image--text understanding. Vision--language models (VLMs) such as CLIP learn transferable representations from image--text supervision~\cite{CLIP}, yet their compositional abilities remain uneven. Controlled benchmarks expose failures to distinguish attribute, relation, and word-order changes~\cite{ARO,Winoground,SugarCrepe}, while targeted probes distinguish concept recognition from successful attribute--object binding~\cite{DoesBind,StuckShuffle}. Figure~\ref{fig:problem} \mbox{illustrates} contrasting attribute-assignment decisions on a~real~ARO~input.\par\endgroup

Existing approaches improve compositional matching through structured supervision, revised learning objectives, and learned alignment functions~\cite{StructureCLIP,IteratedLearning,LABCLIP,CORA}. A complementary direction extracts local evidence at inference using object proposals, grounded subimages, or multiscale crops~\cite{ReCLIP,ComCLIP,GroundingCLIP,SGI}. Such evidence must still be aggregated into a candidate score. In SGI's static matching procedure, each text segment contributes its maximum response over image crops~\cite{SGI}. Our atomic joint-maximum control instead selects the strongest shared view for each proposed attribute--object pair. Both peak-based readouts emphasize the strongest local support; neither directly measures how the two concepts' responses vary together across the crop bank. This distinction motivates our question: can cross-view response relationships improve attribute assignment when the underlying concept measurements are held fixed?

Two-object attribute swaps provide a direct setting for studying this question. The candidates share the same atomic concepts and differ only in their pairings, allowing concept measurement to be separated from candidate assignment. Evaluating every concept on the same ordered views gives its response vector a common set of coordinates. These coordinates make it possible to compare whether attribute and object responses rise and fall together as the observed region changes. Such joint variation provides an image-conditioned association signal for scoring candidate pairings without candidate-specific object localization.

We introduce ViPAIR, a training-free method that scores attribute--object assignments through shared local responses from frozen vision--language encoders. A shared multiscale crop bank supplies the visual observations, and independent attribute and object prompts produce one concept response vector each. ViPAIR standardizes each vector across views, and its primary readout computes Pearson correlation for every candidate attribute--object edge. Summing the selected edge scores yields the assignment score. Both candidates therefore reuse identical concept measurements; their scores differ only through the pairings they select. This construction makes cross-view response correlation directly comparable to peak aggregation under matched inputs (Fig.~\ref{fig:method}).

On 500 ARO image groups excluded from method development, ViPAIR achieves 84.8\% accuracy with frozen CLIP-B/32, compared with 76.2\% for standardized atomic joint maxima. With identical prompts, crops, and standardization, the 8.6-percentage-point improvement isolates the effect of changing the aggregation rule. Complete pipelines also improve over phrase-max matching on SugarCrepe attribute swaps, while evaluation with a frozen SigLIP checkpoint~\cite{siglip2023} examines another encoder setting. Together, these experiments support shared local response relationships as useful evidence for attribute assignment.

Our contributions are threefold:
\begin{itemize}
    \item We establish a matched-measurement comparison for attribute swaps by separating shared concept measurements from candidate pairings, enabling assignment readouts to be evaluated under fixed visual evidence.
    \item We develop ViPAIR, a training-free assignment method whose primary readout aggregates correlations between independently measured concept responses across a shared multiscale crop bank.
    \item We establish an accuracy gain over standardized atomic joint maxima under matched inputs and evaluate complete pipelines on a second benchmark. Post-hoc alternative readouts are competitive, while controlled analyses characterize the roles of view correspondence, text compatibility, and image content in assignment decisions.
\end{itemize}

\endgroup
\section{Related Work}

\paragraph{Compositionality and attribute--object binding.}
Compositional evaluation asks whether image--text compatibility reflects the arrangement of concepts as well as their presence. Winoground pairs images with captions containing the same words in different arrangements~\cite{Winoground}; ARO probes attributes, relations, and order~\cite{ARO}. SugarCrepe reduces exploitable benchmark shortcuts through fluent hard-negative captions and adversarial refinement~\cite{SugarCrepe}. ARPGrounding extends compositional evaluation to visual grounding, testing attribute, relation, and priority understanding through localization~\cite{GroundingChallenges}. These benchmarks probe complementary aspects of composition. Direct binding probes~\cite{DoesBind,StuckShuffle}, analyses of caption-distribution biases~\cite{GoodCREPE}, and studies of data and representation constraints~\cite{DataProperties,BindingFunctions} further inform score interpretation.

\paragraph{Learning compositional representations and alignment.}
Learning-based approaches introduce compositional structure through supervision, representation design, or additional alignment functions. Structure-CLIP incorporates scene-graph knowledge~\cite{StructureCLIP}, while OC-CLIP associates text scene graphs with object-centric visual slots~\cite{OC-CLIP}. CORA composes object, attribute, and relation information through graph attention over text scene graphs~\cite{CORA}. HREM combines within-sample fragment relations with cross-sample instance relations to learn enhanced embeddings~\cite{hrem2023}. These approaches explicitly structure the representations used for matching. Iterated learning instead modifies the training process~\cite{IteratedLearning}, while LABCLIP and Flow-CLIP learn alignment or scoring components around frozen encoders~\cite{LABCLIP,FlowCLIP}. Freezing a backbone therefore differs from eliminating task-specific learning. ViPAIR scores assignments directly from independently measured concept responses, using a fixed correlation readout without encoder updates or a learned alignment module.

\paragraph{Local correspondence and evidence aggregation.}
Fine-grained image--text matching separates two design choices: establishing local correspondences and aggregating their evidence. SCAN estimates region--word alignments through cross-attention~\cite{scan2018}, and IMRAM progressively refines correspondences through recurrent attention memory~\cite{imram2020}. CHAN formulates fragment alignment as coding and pooling, using hard assignment to select informative region--word matches~\cite{chan2023}. In visual semantic embedding, the generalized pooling operator (GPO) instead learns to aggregate local features into global embeddings~\cite{gpo2021}. Local information can therefore contribute to matching through feature aggregation, correspondence-score aggregation, or their combination. More recent methods use dense token--patch evidence: DCSM learns a scorer over similarity maps~\cite{DCSM}, whereas ABE-CLIP combines refined text representations with local matching scores~\cite{ABE-CLIP}. ViPAIR examines the relationship between two concept response vectors indexed by the same image views.

\paragraph{Local observations for training-free inference.}
Inference-time methods also differ in how they obtain the visual evidence to be scored. ReCLIP uses object proposals and spatial reasoning for referring-expression comprehension~\cite{ReCLIP}. ComCLIP constructs subject, object, and predicate subimages~\cite{ComCLIP}, while GroundingCLIP obtains local evidence by grounding entities~\cite{GroundingCLIP}. These methods connect textual units to selected image regions. In open-vocabulary attribute detection, ComCa uses an external image cache constructed using attribute--object compatibility~\cite{comca2025}. Spatial model responses also support attribution in RISE~\cite{RISE} and inference-time diffusion guidance in SynGen and Divide \& Bind~\cite{SynGen,DivideBind}. ViPAIR obtains its observations from a fixed multiscale crop bank shared by all concepts within the input image.

SGI provides a closely related use of shared multiscale crops: its static matching procedure averages the maximum crop responses of individual text segments~\cite{SGI}. ViPAIR differs in both the measured textual units and the aggregation rule. Independent attribute and object prompts yield separate response vectors, whose cross-view correlations score candidate pairings. Our SGI-style baseline applies static phrase-max matching to attribute--object phrases and the full caption. The standardized atomic joint-maximum control uses the same atomic prompts, crop embeddings, and response standardization as ViPAIR, isolating the effect of aggregation on assignment accuracy.

\section{ViPAIR: Attribute Assignment from Shared Local Responses}
\label{sec:method}
\begin{figure*}[t]
\centering\includegraphics[width=\textwidth]{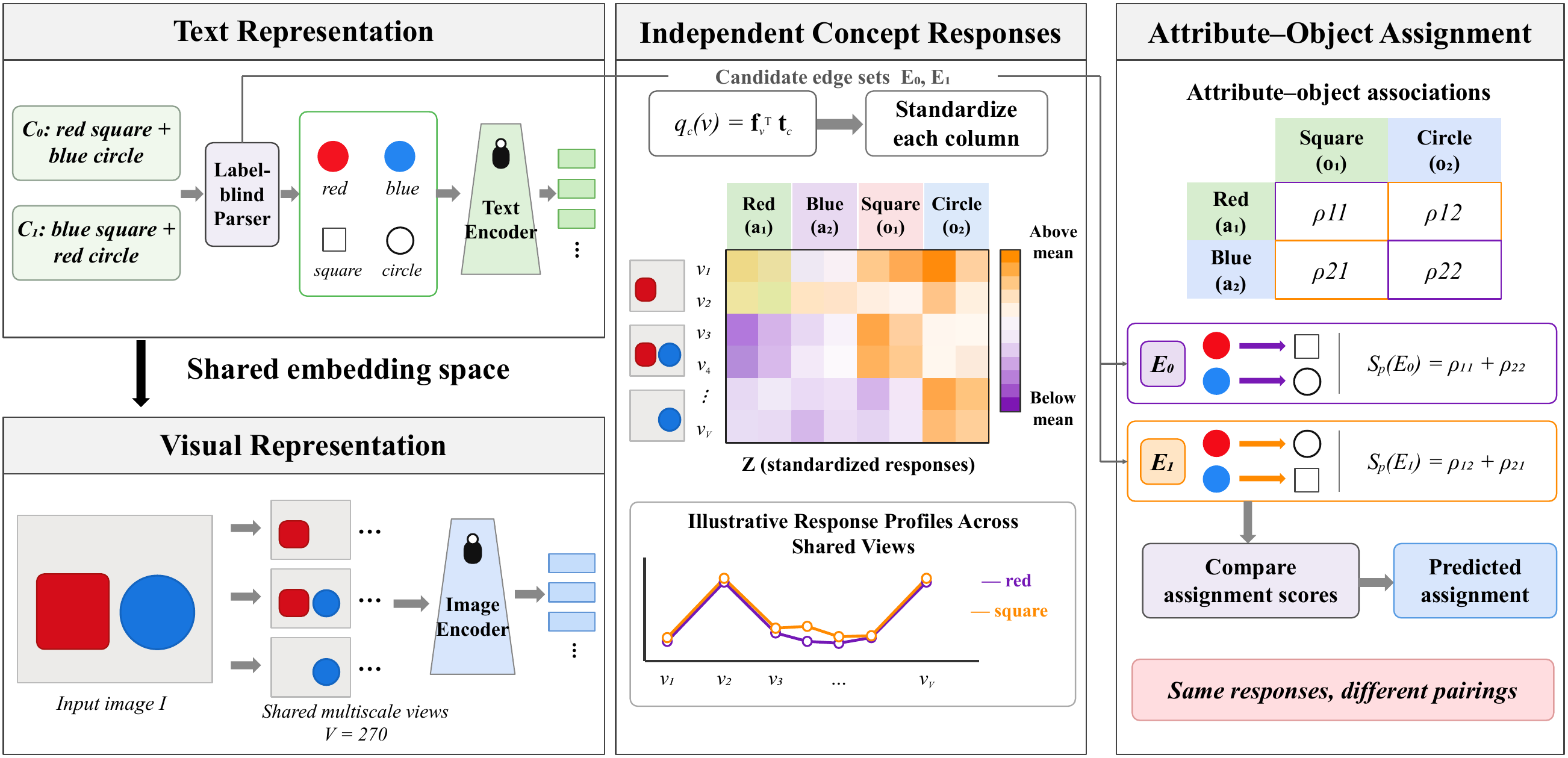}
\caption{Schematic of ViPAIR with Pearson scoring. Frozen encoders independently score the four atomic concepts on the same ordered crop bank. Centering and standardizing each cosine-response column across views gives $Z$. Candidates reuse $Z$ and sum Pearson correlations $\rho_{ij}$ between paired attribute and object columns: $E_0$ pairs red with square and blue with circle, while $E_1$ exchanges these pairings. Changing the candidate assignment for the fixed image requires no re-encoding.}
\label{fig:method}
\end{figure*}

ViPAIR is a training-free method for comparing attribute--object assignments with a frozen vision--language encoder. Given an image and two candidate descriptions containing the same attributes and objects, it first measures each concept independently over a shared set of local views. It then scores each candidate by the associations between the response patterns of its paired attributes and objects. Thus, the candidates share all concept measurements and differ only in the pairs used for scoring (Fig.~\ref{fig:method}).

\subsection{Shared Concepts and Multiscale Views}
\paragraph{Candidate assignments.}
Let $I$ denote an image or a benchmark-provided input region. A label-blind parser extracts the shared attributes and objects from the two candidate descriptions and represents each candidate as a set of attribute--object edges, $E_0$ or $E_1$. For two attributes $a_1,a_2$ and two objects $o_1,o_2$, the candidates have the form $E_0=\{(a_1,o_1),(a_2,o_2)\}$ and $E_1=\{(a_1,o_2),(a_2,o_1)\}$. For ARO, unordered attributes locate complete phrases without specifying ownership; for SugarCrepe, parsing uses symmetric differences between the candidate texts. Ground-truth labels are reserved for evaluation, and no candidate-specific object boxes or masks are provided.

\paragraph{Shared multiscale observations.}
We resize the input and apply a center crop to obtain a $224\times224$ RGB canvas. From this canvas, we construct a deterministic bank of crops with sizes $(32,32)$, $(56,56)$, $(112,112)$, $(224,224)$, $(56,112)$, and $(112,56)$. Half-dimension strides yield 270 views; full strides yield a nested subset of 86 views. The full-image view appears once, and rectangular crops are bicubically stretched to the encoder input size. The primary endpoint uses 270 views; the 86-view subset was not selected based on observed accuracy. Every concept is evaluated on the same ordered view bank, so its responses are aligned by crop coordinates across scales.

\subsection{Independent Responses and Association Scoring}
\label{sec:association}
\paragraph{Concept responses.}
For each attribute $a$ and object $o$, we use the fixed prompts ``a photo of a \{attribute\} object'' and ``a photo of \{object\},'' respectively. Let $V$ denote the number of shared views. Let $\mathbf{f}_v$ be the unit-normalized image embedding of view $v$ and $\mathbf{t}_c$ the unit-normalized text embedding of concept $c$. Their cosine similarity is
\begin{equation}
q_c(v)=\mathbf{f}_v^\mathsf{T}\mathbf{t}_c,\quad v=1,\ldots,V.
\end{equation}
The resulting response matrix has one row per shared view and one column per concept.

\paragraph{Response standardization.}
To compare variation relative to each concept's image-local baseline, we center each response column and divide it by its population standard deviation. Denoting the resulting column by $\mathbf{z}_c\in\mathbb{R}^V$, we set $\mathbf{z}_c$ to zero when the standard deviation is below $10^{-4}$, avoiding amplification of negligible variation.

\paragraph{Assignment score.}
We use the Pearson correlation of standardized response columns to score each attribute--object edge. The score of a candidate assignment is the sum over its edges:
\begin{equation}
S_{\mathrm{P}}(E)=\sum_{(a,o)\in E}\frac{1}{V}\mathbf{z}_a^\mathsf{T}\mathbf{z}_o.
\label{eq:score}
\end{equation}
Both candidates reuse the same columns. Their score difference can therefore be written as
\begin{equation}
\Delta_{\mathrm{P}}=S_{\mathrm{P}}(E_0)-S_{\mathrm{P}}(E_1)=\frac{1}{V}(\mathbf{z}_{a_1}-\mathbf{z}_{a_2})^\mathsf{T}(\mathbf{z}_{o_1}-\mathbf{z}_{o_2}).
\label{eq:relative}
\end{equation}
At each view, the product compares the relative responses of the two attributes with those of the two objects. Positive contributions favor $E_0$, while negative contributions favor $E_1$. Averaging over the crop bank measures their aligned variation without explicit object localization. A common permutation of crop rows leaves the score unchanged.

\paragraph{Image-conditioned similarity.}
Stack the image embeddings as rows of $F$ and let $H=I_V-\mathbf{1}\mathbf{1}^\mathsf{T}/V$, where $I_V$ is the $V\times V$ identity matrix and $\mathbf{1}$ is the $V$-dimensional vector of ones. For informative edges, the correlation can also be expressed as
\begin{equation}
\rho(a,o)=\frac{\mathbf{t}_a^\mathsf{T}F^\mathsf{T}HF\mathbf{t}_o}
{\sqrt{(\mathbf{t}_a^\mathsf{T}F^\mathsf{T}HF\mathbf{t}_a)(\mathbf{t}_o^\mathsf{T}F^\mathsf{T}HF\mathbf{t}_o)}}.
\end{equation}
This is a normalized similarity induced by the positive-semidefinite form $F^\mathsf{T}HF$. It depends on the image's crop features and the fixed text embeddings, and retains text-embedding priors.

\begin{table*}[t]
\centering\small
\setlength{\tabcolsep}{4pt}
\caption{\textbf{Primary and complete-pipeline comparisons.} Accuracy (\%) with 270 crops for local readouts; the original VLM uses one full image. ARO500/CLIP-B/32 is the prespecified primary evaluation on 500 image groups. The SugarCrepe attribute-swap evaluation uses the same 664 pairs from 591 images across backbones, including 292 parsing failures handled by a common backbone-specific fallback across parse-dependent pipelines. SugarCrepe accuracies are caption-pair weighted. SGI-style denotes our implementation of the coarse-grained phrase-matching rule. The lower block reports ViPAIR-minus-comparator gains (pp) with nominal paired 95\% image-cluster CIs. The three primary ARO contrasts pass Holm correction.}
\label{tab:v4-main-comparison}
\begin{tabular*}{\textwidth}{@{\extracolsep{\fill}}lrrrr@{}}
\toprule
 & ARO500 & \multicolumn{3}{c}{Complete SugarCrepe} \\
\cmidrule(lr){2-2}\cmidrule(l){3-5}
Readout / pipeline & CLIP-B/32 & CLIP-B/32 & CLIP-B/16 & SigLIP-B/16 \\
\midrule
\multicolumn{5}{@{}l}{\emph{Full-image or phrase-text references}} \\
Original VLM & 62.20 & 63.93 & 64.91 & 70.18 \\
SGI-style phrase maximum & 69.40 & 70.78 & 71.84 & 74.25 \\
\midrule
\multicolumn{5}{@{}l}{\emph{Shared atomic prompts and crop views}} \\
Raw atomic joint maximum & 77.30 & 69.73 & 70.33 & 74.77 \\
Standardized atomic joint maximum & 76.20 & 69.43 & 69.35 & 73.95 \\
\textbf{ViPAIR (Pearson)} & \textbf{84.80} & 74.25 & 75.90 & 78.61 \\
\bottomrule
\end{tabular*}
\par\smallskip
\begin{tabular*}{\textwidth}{@{\extracolsep{\fill}}llll@{}}
\toprule
Primary ARO comparator & Difference [95\% CI] & SugarCrepe vs. phrase max & Difference [95\% CI] \\
\midrule
Standardized joint maximum & +8.60 [4.60, 12.70] & CLIP-B/32 & +3.46 [0.15, 6.86] \\
Raw joint maximum & +7.50 [3.50, 11.60] & CLIP-B/16 & +4.07 [0.90, 7.36] \\
SGI-style phrase maximum & +15.40 [10.60, 20.20] & SigLIP-B/16 & +4.37 [1.36, 7.47] \\
\bottomrule
\end{tabular*}
\end{table*}

\subsection{Matched Comparisons and Inference}
\paragraph{Matched atomic readouts.}
To assess the aggregation rule under matched inputs, we compare Pearson scoring with a joint-maximum readout. For each edge, the latter selects the strongest joint response on a shared view and averages these scores across edges:
\begin{equation}
S_{\max}(E)=\frac{1}{|E|}\sum_{(a,o)\in E}\max_v\frac{q_a(v)+q_o(v)}{2}.
\label{eq:atomic-max}
\end{equation}
The raw variant uses the cosine responses $q$; the standardized variant substitutes $z$ and thus shares the prompts, views, and response standardization used by Pearson. The two concepts of an edge are evaluated on the same view, while different edges may select the same view.

\paragraph{Phrase matching and decision.}
The SGI-style coarse-grained comparison uses two literal attribute--object phrases and the complete caption. It averages their independently selected maximum crop cosines. Any text can select any crop, including the full view, with no exclusivity constraint or fitted weights. Our project-authored implementation follows the static rule with the rectangular resize convention above. It shares the crop bank with ViPAIR but uses a different text representation.

For each successfully parsed pair, inference compares the two candidate scores; all local readouts reuse crop encodings. Global CLIP uses one full-region view. Pairwise parse failure triggers the backbone's original full-caption fallback. In natural-image accuracy, absolute score gaps of at most $10^{-6}$ are treated as ties and receive half credit.

\section{Experiments}
\label{sec:natural}

ViPAIR improves attribute assignment by correlating concept responses across shared views. We measure the gain under matched inputs, evaluate it across frozen encoders, and use controlled changes to the responses and images to explain the resulting decisions.

\begin{table*}[t]
\centering\small
\setlength{\tabcolsep}{4pt}
\caption{\textbf{Readout design and correspondence diagnostics.} ARO500, CLIP-B/32, 270 crops. (A) Post-hoc comparison using identical standardized concept responses; $\dagger$ marks alternative readouts. (B) Exploratory Pearson response transformations. Permutations preserve each concept's response values and fix the full-image row. Permutation accuracy averages 50 fixed seeds per question before equal weighting of image groups. Drop is original minus transformed accuracy (pp). Intervals are nominal 95\% image-cluster CIs, paired for differences; --- denotes entries not shown. Section~\ref{sec:mechanism} describes the response transformations.}
\label{tab:v4-readout-diagnostics}
\begin{tabular*}{\textwidth}{@{\extracolsep{\fill}}llrr@{}}
\toprule
\multicolumn{4}{@{}l}{\textbf{A. Readout design}} \\
Readout & Evidence aggregated & \shortstack{Accuracy (\%)\\{}[95\% CI]} & \shortstack{Pearson $-$ readout (pp)\\{}[95\% CI]} \\
\midrule
Pearson & Response correlation & 84.80 [81.60, 88.00] & Reference \\
JS$^{\dagger}$ & View distributions, $T=1$ & 85.00 [81.80, 88.00] & $-0.20$ [$-2.20$, 2.00] \\
Top-5$^{\dagger}$ & Top five joint responses / edge & 83.00 [79.60, 86.20] & +1.80 [$-1.60$, 5.20] \\
Standardized joint max. & Strongest joint response per edge & 76.20 [72.50, 79.80] & --- \\
\bottomrule
\end{tabular*}
\par\smallskip
\begin{tabular*}{\textwidth}{@{\extracolsep{\fill}}llrr@{}}
\toprule
\multicolumn{4}{@{}l}{\textbf{B. Response correspondence}} \\
Condition & Operation on crop rows & Accuracy (\%) & Drop (pp) [95\% CI] \\
\midrule
Original Pearson & No transformation & 84.80 & Reference \\
Scale-group mean removal & Subtract group means & 83.80 & --- \\
Common permutation & Same permutation across atoms & 84.80 & 0 (invariant) \\
Independent within-size & Per-atom, within width/height & 59.16 & 25.64 [22.50, 28.76] \\
Independent global & Per-atom, all non-full rows & 50.46 & 34.34 [31.14, 37.45] \\
\bottomrule
\end{tabular*}
\end{table*}

\subsection{Experimental Setup}

Our primary evaluation uses frozen CLIP-B/32 and 270 crops on ARO500, comprising 500 original-image groups excluded from method development and exploration. We fixed the endpoint and three primary contrasts before scoring. Pearson and standardized atomic joint maximum use identical atomic prompts, crop embeddings, and standardized response columns, isolating the effect of aggregation. Section~\ref{sec:method} defines the readouts and shared crop bank.

The complete SugarCrepe pipelines are evaluated on 664 attribute-swap pairs from 591 images. Of these, 372 pairs from 351 images pass parsing. The remaining 292 pairs receive the same backbone-specific original-model fallback across parse-dependent pipelines. Natural-image accuracy gives half credit to ties, and SugarCrepe estimates weight caption pairs equally.

Paired nominal 95\% confidence intervals (CIs) use original-image-group resampling. Holm correction applies to the three prespecified ARO contrasts. The attribute-word follow-up uses its own Holm family.

\subsection{Attribute Assignment Performance}

\paragraph{Cross-view aggregation improves assignment accuracy.}
ViPAIR reaches 84.8\% on ARO500, improving over standardized atomic joint maximum (76.2\%) by 8.60 percentage points (pp, paired 95\% CI $[4.60,12.70]$, Table~\ref{tab:v4-main-comparison}). Joint maximum selects the strongest joint response for each pair. ViPAIR instead scores how the same two concept responses vary together across crops. The matched comparison establishes the value of cross-view response association for assignment. ViPAIR also improves over raw atomic joint maximum (77.3\%) by 7.50 pp and SGI-style phrase maximum (69.4\%) by 15.40 pp. The raw-maximum comparison also changes response standardization, whereas the phrase-maximum comparison evaluates the complete pipelines with different text representations. All three contrasts pass Holm correction.

\paragraph{Gains across frozen encoders.}
On the complete SugarCrepe pipeline, ViPAIR improves over phrase maximum by 3.46 pp with CLIP-B/32, 4.07 pp with CLIP-B/16, and 4.37 pp with SigLIP-B/16~\cite{siglip2023} (Table~\ref{tab:v4-main-comparison}). With CLIP-B/32, the gain is 6.18 pp on the 372 parsed pairs (95\% CI $[0.27,12.06]$) and 3.46 pp across all 664 pairs (95\% CI $[0.15,6.86]$), including the 292 shared fallback cases. On the same ARO500 groups, ViPAIR retains its advantage with the fixed SigLIP-B/16 checkpoint, reaching 88.0\% versus 81.5\% for standardized joint maximum.

\paragraph{Attribute vocabulary.}
The matched-input gain extends to a different attribute vocabulary. On 204 previously unscored ARO image groups selected by a fixed material or state/posture phrase rule, ViPAIR reaches 82.84\% versus 69.36\% for standardized joint maximum, a gain of 13.48 pp (95\% CI $[6.86,20.10]$). Each pair contains at least one qualifying phrase and neither attribute matches the complete-phrase color lexicon. The readout uses the same prompt templates and scoring rule as in the primary evaluation.

\subsection{Readout Choice and View Correspondence}
\label{sec:mechanism}

\paragraph{Shared responses support multiple readouts.}
\label{sec:alternatives}
In a post-hoc comparison on the same ARO500 response columns, Pearson reaches 84.8\%, Jensen--Shannon (JS) similarity reaches 85.0\%, and Top-5 aggregation reaches 83.0\% (Table~\ref{tab:v4-readout-diagnostics}A). JS compares distributions over shared views, while Top-5 pools the five strongest joint responses per edge. The paired intervals against Pearson span zero. The three readouts show that both response patterns and multiple joint peaks provide effective assignment evidence.

\paragraph{View correspondence carries assignment information.}
A common crop permutation preserves the response pairings and leaves Pearson scores unchanged. Independent permutations preserve each column's response values and break correspondence across concepts. Accuracy falls by 25.64 pp to 59.16\% when crops are shuffled within width/height groups and by 34.34 pp to 50.46\% when all non-full-image rows can mix (Table~\ref{tab:v4-readout-diagnostics}B). The permutations fix the full-image row. We average correctness over 50 fixed seeds per question before computing image-group averages. With correspondence intact, subtracting each size group's mean response retains 83.8\% accuracy. These interventions show that ViPAIR draws predictive information from how concept responses align on individual views. For JS on ARO500, a common permutation also preserves accuracy.
Independent permutations cause a larger drop when they mix crop
sizes than when they preserve crop-size groups.

\subsection{Interpreting Assignment Decisions}

\begin{figure}[t]
    \centering
    \includegraphics[width=\columnwidth]{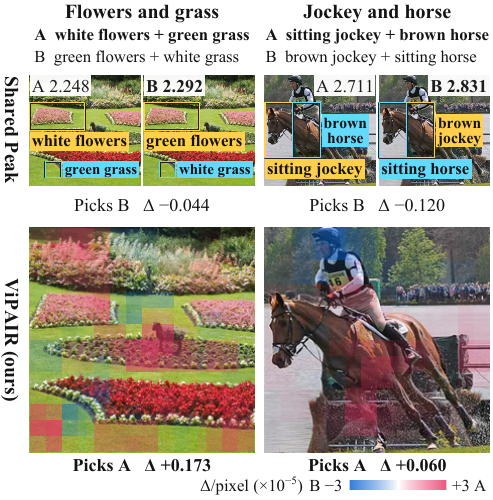}
    \caption{Two ARO500 examples selected post hoc (CLIP-B/32, 270 crops). Both readouts use the same standardized concept responses $z$. A denotes the benchmark assignment and B the swapped assignment. The margin is \mbox{$\Delta=S(A)-S(B)$}. Shared Peak denotes the standardized atomic joint maximum in Eq.~\eqref{eq:atomic-max}. Boxes indicate the maximizing crop for each attribute--object pair. The heatmaps show the spatial distribution of view contributions to the ViPAIR margin. Each contribution is spread evenly over its crop. Pink favors A and blue favors B.
    Photos adapted from \href{https://www.flickr.com/photos/ell-r-brown/9285518514/}{\emph{Kingston Lacy Gardens - Kingston Lacy Estate - flower borders}} by Elliott Brown (left) and \href{https://www.flickr.com/photos/ross_elliott/8726090485/}{\emph{JosephMurphy-ElectricCruise 0513 5011}} by Ross Elliott (right), both under \href{https://creativecommons.org/licenses/by/2.0/}{CC~BY~2.0}. We cropped and resized both photos and added labels, boxes, and heatmaps.}
    \label{fig:response-evidence}
\end{figure}

\paragraph{How shared responses change the predicted pairing.}
ViPAIR recovers the benchmark pairing for the flowers and grass (Fig.~\ref{fig:response-evidence}, left) and the jockey and horse (right). Shared Peak selects the swap. In both examples, swapping the attribute--object pairings leaves the set of maximizing crops unchanged. The maximizing crops remain associated with the same objects in the first example and with the same attributes in the second. With identical response columns, Shared Peak yields benchmark-minus-swap margins of $-0.044$ and $-0.120$, whereas ViPAIR yields $+0.173$ and $+0.060$ for the two examples, respectively.

\begingroup\clubpenalties 2 10000 0 \widowpenalties 2 10000 0\relax
Equation~\eqref{eq:relative} computes the Pearson margin by averaging products of relative attribute and object responses over the crop bank. The overlays show where these contributions accumulate to favor the benchmark pairing.

Two additional examples from the attribute-word analysis illustrate
both outcomes. Let $T_0$ and $T_1$ denote the two candidates in
evaluation order. The benchmark favors $T_1$ in both examples.
On VG4856, the ViPAIR score for $T_0$ minus that for $T_1$ is
$-0.2073$, so ViPAIR selects $T_1$ while Shared Peak ties.
On VG2328511, the difference is $+0.1656$, so ViPAIR selects
the incorrect $T_0$ while Shared Peak selects~$T_1$.

\begin{table}[t]
\centering\small
\setlength{\tabcolsep}{3pt}
\caption{\textbf{Text and image dependence.} Post-hoc controls on separate cohorts with CLIP-B/32, 270 crops for Pearson. A: ARO500 accuracy and paired gain over the image-free text rule; neither readout ties. B: agreement with original labels under corresponding or reassigned images, not donor-caption accuracy. The difference is corresponding minus reassigned. Nominal paired 95\% intervals use 10,000 resamples of original images (A) or donor-pair blocks (B); B is conditional on the fixed cohort and mapping.}
\label{tab:dependence-controls}
\begin{tabular*}{\columnwidth}{@{\extracolsep{\fill}}lr@{}}
\toprule
\multicolumn{2}{@{}l}{\textbf{A. Text compatibility: 500 image groups}} \\
Text rule: correct (\%) & 394/500 (78.80) \\
Pearson: correct (\%) & 424/500 (84.80) \\
Gain (pp) [95\% CI] & +6.00 [1.800, 10.005] \\
Errors corrected / introduced & 73 / 43 \\
\midrule
\multicolumn{2}{@{}l}{\textbf{B. Reassignment: 128 questions / 64 blocks}} \\
Corresponding: agree (\%) & 105/128 (82.03) \\
Reassigned: agree (\%) & 90/128 (70.31) \\
Difference (pp) [95\% CI] & +11.72 [0.78, 23.44] \\
Separate text rule: correct & 100/128 \\
\bottomrule
\end{tabular*}
\end{table}

\paragraph{Text compatibility and image dependence.}
ViPAIR improves over image-free text compatibility by 6.00 pp on ARO500 (95\% CI $[1.800,10.005]$, Table~\ref{tab:dependence-controls}A). The text rule sums cosine similarities between paired attribute and object prompt embeddings and reaches 78.8\%. ViPAIR corrects 73 of the text rule's errors and introduces 43, yielding 84.8\% overall.

Reassigning images reduces ViPAIR's agreement with the original labels from 82.03\% to 70.31\%, a drop of 11.72 pp (95\% CI $[0.78,23.44]$, Table~\ref{tab:dependence-controls}B). Each of the 128 questions retains its captions, prompts, and original label and receives all concept responses from one donor image. The paired interval uses the 64 donor-pair blocks. The drop shows that ViPAIR's assignment decisions respond to changes in the input image.

\subsection{Controlled Attribute Assignment}
\label{sec:controlled}

\begin{figure}[t]
    \centering
    \includegraphics[width=\columnwidth]{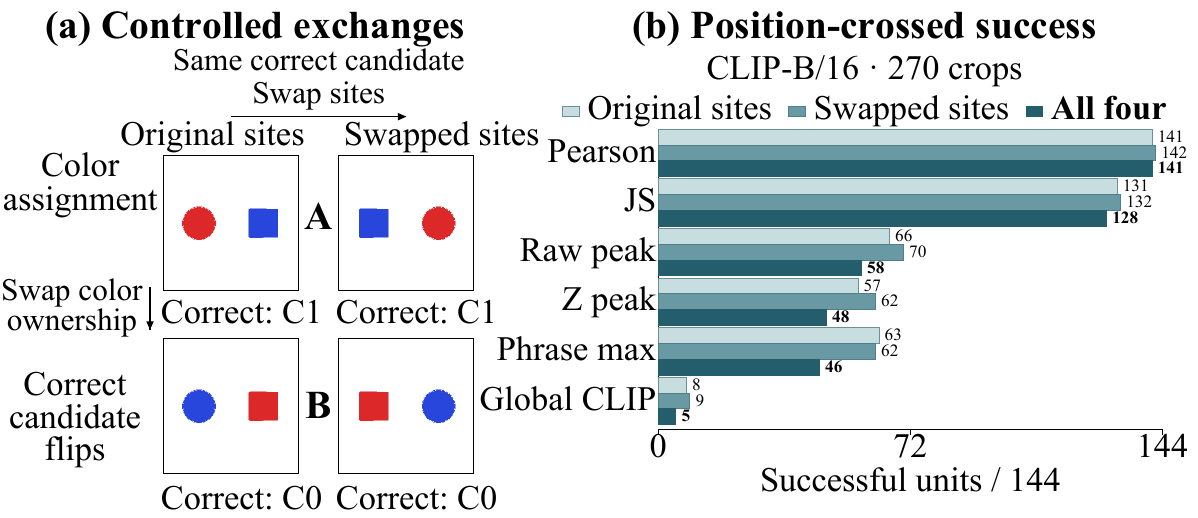}
    \caption{Position-crossed attribute assignment (CLIP-B/16, 270 crops). (a) Archived stimuli from the horizontal-large unit. Assignments A and B have correct candidates C1 (red circle and blue square) and C0 (blue circle and red square), respectively. Color exchange flips the correct candidate, while site exchange preserves it. (b) Successful units out of 144. Original sites and Swapped sites each require both ownership assignments to be correct at that site order. All four requires success at both site orders within the same unit. A tie counts as a failure.}
    \label{fig:controlled}
\end{figure}

Color-ownership exchange reverses the correct candidate, while exchanging the shapes' sites preserves it (Fig.~\ref{fig:controlled}a). Following SGI's use of controlled attribute-swap rendering~\cite{SGI}, we cross six unordered shape pairs, six unordered color pairs, and four layouts. The resulting 144 units contain four images each, with two ownership assignments at two site orders. Site exchange translates the original shape masks and preserves their area, orientation, background, and the overall RGB histogram. All isolated shape--color combinations pass the recognition checks. The evaluation retains all units.

With CLIP-B/16 and 270 crops, ViPAIR correctly assigns colors in all four images for 141 of 144 units, compared with 48 for standardized joint maximum (Fig.~\ref{fig:controlled}b). The strict success rate improves by 64.58 pp (paired 95\% CI $[53.47,75.69]$). Each of the four correct-candidate margins must exceed the tie tolerance. The paired interval resamples the 36 shape-pair/color-pair cells with their layouts and frames retained. ViPAIR solves both ownership assignments in 141 units at the original sites and 142 at the exchanged sites. All 141 original-site successes remain correct after exchange. ViPAIR thus tracks color ownership across the tested sites.

\endgroup
\subsection{Observation Budget and Latency}
\label{sec:cost}

The secondary 86-crop setting reaches 85.0\% on ARO500 alongside 84.8\% at the prespecified 270-crop endpoint. In a separate 32-image pilot with warm CLIP-B/32 and cached text, the smaller crop bank reduces median single-image request latency from 294.2 to 96.2\,ms. The timed request covers crop construction, encoding, and scoring, with file I/O and model loading outside the timed interval. Visual preprocessing and encoding account for most of the latency in both crop-based pipelines.

\paragraph{Interpretation.}
Evidence aggregation is a consequential component of attribute--object assignment with frozen vision--language encoders. The matched-input comparison shows that cross-view correlation improves assignment accuracy using the same concept measurements as standardized joint-peak matching. Competitive post-hoc readouts further show that the same shared concept responses support multiple effective aggregation rules. Shared multiscale views align independently measured concept responses, making their relationships available for scoring competing assignments. The controls characterize the readout's observable dependence on image content and cross-concept view correspondence; these associations can reflect both semantic relationships and shared visibility or crop geometry. These findings characterize assignment behavior without identifying a unique internal binding mechanism. Compositional evaluation should therefore assess observation and aggregation procedures alongside frozen representations. Richer assignments and more efficient view selection offer natural extensions of this framework.

\section{Conclusion}

We introduced ViPAIR, a training-free method for attribute--object assignment with frozen vision--language encoders. ViPAIR independently measures attribute and object responses across shared multiscale views and scores candidate assignments by aggregating cross-view correlations between paired concepts. In the prespecified evaluation on held-out ARO image groups, cross-view correlation yielded higher assignment accuracy than standardized joint-peak matching with the same CLIP-B/32 encoder, prompts, crops, and standardization. On SugarCrepe, the complete pipeline also outperformed phrase-maximum matching across the evaluated attribute-swap pairs. Cross-view response associations provide evidence for distinguishing competing attribute assignments, and the choice of aggregation rule can affect compositional discrimination even when the underlying encoder measurements are identical.

\label{paper:main-end}
\clearpage
\pdfbookmark[1]{Use of AI Tools}{tools}
\section*{Use of AI Tools}
\label{paper:LLM-start}
We used OpenAI ChatGPT to discuss our research ideas and possible experimental designs, refine the writing and discussion of related work, and review the manuscript structure. OpenAI Codex helped us implement code, screen examples, prepare Figure~\ref{fig:response-evidence} from cached responses, and format the manuscript in \LaTeX. We reviewed and verified the code and suggestions as appropriate. We made the research decisions, conducted and evaluated the experiments, and take full responsibility for the paper.
{
    \small
    \pdfbookmark[1]{References}{references}

}
\label{paper:document-end}

\begin{thebibliography}{32}
\providecommand{\natexlab}[1]{#1}
\providecommand{\url}[1]{\texttt{#1}}
\expandafter\ifx\csname urlstyle\endcsname\relax
  \providecommand{\doi}[1]{doi: #1}\else
  \providecommand{\doi}{doi: \begingroup \urlstyle{rm}\Url}\fi

\bibitem[Assouel et~al.(2025)Assouel, Astolfi, Bordes, Drozdzal, and Romero-Soriano]{OC-CLIP}
Rim Assouel, Pietro Astolfi, Florian Bordes, Michal Drozdzal, and Adriana Romero-Soriano.
\newblock {Object-centric binding in Contrastive Language-Image Pretraining}.
\newblock In \emph{Advances in Neural Information Processing Systems}, pages 131418--131458, 2025.
\newblock \href{https://proceedings.neurips.cc/paper_files/paper/2025/hash/be6047b64b8e38bc8af2d2c6aec9c4ae-Abstract-Conference.html}{Publisher version}.

\bibitem[Chen et~al.(2020)Chen, Ding, Liu, Lin, Liu, and Han]{imram2020}
Hui Chen, Guiguang Ding, Xudong Liu, Zijia Lin, Ji Liu, and Jungong Han.
\newblock {IMRAM: Iterative Matching With Recurrent Attention Memory for Cross-Modal Image-Text Retrieval}.
\newblock In \emph{Proceedings of the IEEE/CVF Conference on Computer Vision and Pattern Recognition}, pages 12655--12663, 2020.
\newblock \href{https://openaccess.thecvf.com/content_CVPR_2020/html/Chen_IMRAM_Iterative_Matching_With_Recurrent_Attention_Memory_for_Cross-Modal_Image-Text_CVPR_2020_paper.html}{Publisher version}.

\bibitem[Chen et~al.(2021)Chen, Hu, Wu, Jiang, and Wang]{gpo2021}
Jiacheng Chen, Hexiang Hu, Hao Wu, Yuning Jiang, and Changhu Wang.
\newblock {Learning the Best Pooling Strategy for Visual Semantic Embedding}.
\newblock In \emph{Proceedings of the IEEE/CVF Conference on Computer Vision and Pattern Recognition}, pages 15789--15798, 2021.
\newblock \href{https://openaccess.thecvf.com/content/CVPR2021/html/Chen_Learning_the_Best_Pooling_Strategy_for_Visual_Semantic_Embedding_CVPR_2021_paper.html}{Publisher version}.

\bibitem[Fu et~al.(2023)Fu, Mao, Song, and Zhang]{hrem2023}
Zheren Fu, Zhendong Mao, Yan Song, and Yongdong Zhang.
\newblock {Learning Semantic Relationship Among Instances for Image-Text Matching}.
\newblock In \emph{Proceedings of the IEEE/CVF Conference on Computer Vision and Pattern Recognition}, pages 15159--15168, 2023.
\newblock \href{https://openaccess.thecvf.com/content/CVPR2023/html/Fu_Learning_Semantic_Relationship_Among_Instances_for_Image-Text_Matching_CVPR_2023_paper.html}{Publisher version}.

\bibitem[Garosi et~al.(2025)Garosi, Conti, Liu, Ricci, and Mancini]{comca2025}
Marco Garosi, Alessandro Conti, Gaowen Liu, Elisa Ricci, and Massimiliano Mancini.
\newblock {Compositional Caching for Training-free Open-vocabulary Attribute Detection}.
\newblock In \emph{Proceedings of the IEEE/CVF Conference on Computer Vision and Pattern Recognition}, pages 15098--15107, 2025.
\newblock \href{https://openaccess.thecvf.com/content/CVPR2025/html/Garosi_Compositional_Caching_for_Training-free_Open-vocabulary_Attribute_Detection_CVPR_2025_paper.html}{Publisher version}.

\bibitem[Gurung et~al.(2026)Gurung, Hoffmann, and Brox]{DataProperties}
Bijay Gurung, David~T. Hoffmann, and Thomas Brox.
\newblock {Common Data Properties Limit Object-Attribute Binding in CLIP}.
\newblock In \emph{Pattern Recognition (DAGM GCPR 2025)}, pages 353--368. Springer, 2026.
\newblock \href{https://link.springer.com/chapter/10.1007/978-3-032-12840-9_23}{Publisher version}.

\bibitem[Hsieh et~al.(2023)Hsieh, Zhang, Ma, Kembhavi, and Krishna]{SugarCrepe}
Cheng-Yu Hsieh, Jieyu Zhang, Zixian Ma, Aniruddha Kembhavi, and Ranjay Krishna.
\newblock {SugarCrepe: Fixing Hackable Benchmarks for Vision-Language Compositionality}.
\newblock In \emph{Advances in Neural Information Processing Systems}, pages 31096--31116, 2023.
\newblock \href{https://proceedings.neurips.cc/paper_files/paper/2023/hash/63461de0b4cb760fc498e85b18a7fe81-Abstract-Datasets_and_Benchmarks.html}{Publisher version}.

\bibitem[Huang et~al.(2024)Huang, Tang, Chen, Zhang, Zhang, Chen, Zhao, Zhao, Lv, Hu, and Zhang]{StructureCLIP}
Yufeng Huang, Jiji Tang, Zhuo Chen, Rongsheng Zhang, Xinfeng Zhang, Weijie Chen, Zeng Zhao, Zhou Zhao, Tangjie Lv, Zhipeng Hu, and Wen Zhang.
\newblock {Structure-CLIP: Towards Scene Graph Knowledge to Enhance Multi-Modal Structured Representations}.
\newblock In \emph{Proceedings of the AAAI Conference on Artificial Intelligence}, pages 2417--2425, 2024.
\newblock \href{https://ojs.aaai.org/index.php/AAAI/article/view/28017}{Publisher version}.

\bibitem[Jiang et~al.(2024)Jiang, He, Xu, and Wang]{ComCLIP}
Kenan Jiang, Xuehai He, Ruize Xu, and Xin~Eric Wang.
\newblock {ComCLIP: Training-Free Compositional Image and Text Matching}.
\newblock In \emph{Proceedings of NAACL: Human Language Technologies (Volume 1: Long Papers)}, pages 6639--6659, 2024.
\newblock \href{https://aclanthology.org/2024.naacl-long.370/}{Publisher version}.

\bibitem[Kang et~al.(2025)Kang, Song, Gkioxari, and Perona]{DCSM}
Raphi Kang, Yue Song, Georgia Gkioxari, and Pietro Perona.
\newblock {Is CLIP ideal? No. Can we fix it? Yes!}
\newblock In \emph{Proceedings of the IEEE/CVF International Conference on Computer Vision}, pages 22436--22446, 2025.
\newblock \href{https://openaccess.thecvf.com/content/ICCV2025/html/Kang_Is_CLIP_ideal_No._Can_we_fix_it_Yes_ICCV_2025_paper.html}{Publisher version}.

\bibitem[Koishigarina et~al.(2026)Koishigarina, Uselis, and Oh]{LABCLIP}
Darina Koishigarina, Arnas Uselis, and Seong~Joon Oh.
\newblock {CLIP Behaves like a Bag-of-Words Model Cross-modally but not Uni-modally}.
\newblock In \emph{International Conference on Learning Representations}, pages 96106--96127, 2026.
\newblock \href{https://proceedings.iclr.cc/paper_files/paper/2026/hash/9b2ab8493a5cbb4f6c4871958f0e6c13-Abstract-Conference.html}{Publisher version}.

\bibitem[Lee et~al.(2018)Lee, Chen, Hua, Hu, and He]{scan2018}
Kuang-Huei Lee, Xi Chen, Gang Hua, Houdong Hu, and Xiaodong He.
\newblock {Stacked Cross Attention for Image-Text Matching}.
\newblock In \emph{Computer Vision -- ECCV 2018}, pages 212--228. Springer, 2018.
\newblock \href{https://link.springer.com/chapter/10.1007/978-3-030-01225-0_13}{Publisher version}.

\bibitem[Lewis et~al.(2024)Lewis, Nayak, Yu, Yu, Merullo, Bach, and Pavlick]{DoesBind}
Martha Lewis, Nihal~V. Nayak, Peilin Yu, Qinan Yu, Jack Merullo, Stephen~H. Bach, and Ellie Pavlick.
\newblock {Does CLIP Bind Concepts? Probing Compositionality in Large Image Models}.
\newblock In \emph{Findings of the Association for Computational Linguistics: EACL 2024}, pages 1487--1500, 2024.
\newblock \href{https://aclanthology.org/2024.findings-eacl.101/}{Publisher version}.

\bibitem[Li et~al.(2023)Li, Keuper, Zhang, and Khoreva]{DivideBind}
Yumeng Li, Margret Keuper, Dan Zhang, and Anna Khoreva.
\newblock {Divide \& Bind Your Attention for Improved Generative Semantic Nursing}.
\newblock In \emph{Proceedings of the 34th British Machine Vision Conference}. BMVA Press, 2023.
\newblock \href{https://proceedings.bmvc2023.org/366/}{Publisher version}.

\bibitem[Miranda et~al.(2026)Miranda, Salaberria, Agirre, and Azkune]{SGI}
Imanol Miranda, Ander Salaberria, Eneko Agirre, and Gorka Azkune.
\newblock {Revisiting Compositionality in Dual-Encoder Vision-Language Models: The Role of Inference}.
\newblock Preprint, \href{https://arxiv.org/abs/2604.11496v2}{arXiv:2604.11496v2}, 2026.

\bibitem[Pan et~al.(2023)Pan, Wu, and Zhang]{chan2023}
Zhengxin Pan, Fangyu Wu, and Bailing Zhang.
\newblock {Fine-Grained Image-Text Matching by Cross-Modal Hard Aligning Network}.
\newblock In \emph{Proceedings of the IEEE/CVF Conference on Computer Vision and Pattern Recognition}, pages 19275--19284, 2023.
\newblock \href{https://openaccess.thecvf.com/content/CVPR2023/html/Pan_Fine-Grained_Image-Text_Matching_by_Cross-Modal_Hard_Aligning_Network_CVPR_2023_paper.html}{Publisher version}.

\bibitem[Petsiuk et~al.(2018)Petsiuk, Das, and Saenko]{RISE}
Vitali Petsiuk, Abir Das, and Kate Saenko.
\newblock {RISE: Randomized Input Sampling for Explanation of Black-box Models}.
\newblock In \emph{Proceedings of the British Machine Vision Conference}. BMVA Press, 2018.
\newblock \href{https://bmva-archive.org.uk/bmvc/2018/contents/papers/1064.pdf}{Publisher version}.

\bibitem[Pham et~al.(2024)Pham, Huynh, Lim, and Shrivastava]{CORA}
Khoi Pham, Chuong Huynh, Ser-Nam Lim, and Abhinav Shrivastava.
\newblock {Composing Object Relations and Attributes for Image-Text Matching}.
\newblock In \emph{Proceedings of the IEEE/CVF Conference on Computer Vision and Pattern Recognition}, pages 14354--14363, 2024.
\newblock \href{https://openaccess.thecvf.com/content/CVPR2024/html/Pham_Composing_Object_Relations_and_Attributes_for_Image-Text_Matching_CVPR_2024_paper.html}{Publisher version}.

\bibitem[Radford et~al.(2021)Radford, Kim, Hallacy, Ramesh, Goh, Agarwal, Sastry, Askell, Mishkin, Clark, Krueger, and Sutskever]{CLIP}
Alec Radford, Jong~Wook Kim, Chris Hallacy, Aditya Ramesh, Gabriel Goh, Sandhini Agarwal, Girish Sastry, Amanda Askell, Pamela Mishkin, Jack Clark, Gretchen Krueger, and Ilya Sutskever.
\newblock {Learning Transferable Visual Models From Natural Language Supervision}.
\newblock In \emph{Proceedings of the 38th International Conference on Machine Learning}, pages 8748--8763. PMLR, 2021.
\newblock \href{https://proceedings.mlr.press/v139/radford21a.html}{Publisher version}.

\bibitem[Rassin et~al.(2023)Rassin, Hirsch, Glickman, Ravfogel, Goldberg, and Chechik]{SynGen}
Royi Rassin, Eran Hirsch, Daniel Glickman, Shauli Ravfogel, Yoav Goldberg, and Gal Chechik.
\newblock {Linguistic Binding in Diffusion Models: Enhancing Attribute Correspondence through Attention Map Alignment}.
\newblock In \emph{Advances in Neural Information Processing Systems}, pages 3536--3559, 2023.
\newblock \href{https://proceedings.neurips.cc/paper_files/paper/2023/hash/0b08d733a5d45a547344c4e9d88bb8bc-Abstract-Conference.html}{Publisher version}.

\bibitem[Subramanian et~al.(2022)Subramanian, Merrill, Darrell, Gardner, Singh, and Rohrbach]{ReCLIP}
Sanjay Subramanian, William Merrill, Trevor Darrell, Matt Gardner, Sameer Singh, and Anna Rohrbach.
\newblock {ReCLIP: A Strong Zero-Shot Baseline for Referring Expression Comprehension}.
\newblock In \emph{Proceedings of the 60th Annual Meeting of the Association for Computational Linguistics (Volume 1: Long Papers)}, pages 5198--5215, 2022.
\newblock \href{https://aclanthology.org/2022.acl-long.357/}{Publisher version}.

\bibitem[Tamir et~al.(2026)Tamir, Green, Tzachor, Shimshi, Samuel, Patashnik, and Ben-Ari]{StuckShuffle}
Netanel~Y. Tamir, Michael Green, Issar Tzachor, Or Shimshi, Dvir Samuel, Or Patashnik, and Rami Ben-Ari.
\newblock {Stuck on Shuffle: On Attribute-Object Binding in Vision-Language Models}.
\newblock Preprint, \href{https://arxiv.org/abs/2610.22602v1}{arXiv:2610.22602v1}, 2026.

\bibitem[Thrush et~al.(2022)Thrush, Jiang, Bartolo, Singh, Williams, Kiela, and Ross]{Winoground}
Tristan Thrush, Ryan Jiang, Max Bartolo, Amanpreet Singh, Adina Williams, Douwe Kiela, and Candace Ross.
\newblock {Winoground: Probing Vision and Language Models for Visio-Linguistic Compositionality}.
\newblock In \emph{Proceedings of the IEEE/CVF Conference on Computer Vision and Pattern Recognition}, pages 5238--5248, 2022.
\newblock \href{https://openaccess.thecvf.com/content/CVPR2022/html/Thrush_Winoground_Probing_Vision_and_Language_Models_for_Visio-Linguistic_Compositionality_CVPR_2022_paper.html}{Publisher version}.

\bibitem[Udandarao et~al.(2025)Udandarao, Cherti, Karthik, Jitsev, Albanie, and Bethge]{GoodCREPE}
Vishaal Udandarao, Mehdi Cherti, Shyamgopal Karthik, Jenia Jitsev, Samuel Albanie, and Matthias Bethge.
\newblock {A Good CREPE needs more than just Sugar: Investigating Biases in Compositional Vision-Language Benchmarks}.
\newblock Preprint, \href{https://arxiv.org/abs/2506.08227v1}{arXiv:2506.08227v1}, 2025.

\bibitem[Uselis et~al.(2026)Uselis, Koishigarina, and Oh]{BindingFunctions}
Arnas Uselis, Darina Koishigarina, and Seong~Joon Oh.
\newblock {How can embedding models bind concepts?}
\newblock In \emph{International Conference on Machine Learning}, pages 123108--123135. PMLR, 2026.
\newblock \href{https://proceedings.mlr.press/v306/uselis26b.html}{Publisher version}.

\bibitem[Vongala et~al.(2025)Vongala, Srivastava, and Ko\v{s}eck\'{a}]{GroundingCLIP}
Madhukar~Reddy Vongala, Saurabh Srivastava, and Jana Ko\v{s}eck\'{a}.
\newblock {Compositional Image-Text Matching and Retrieval by Grounding Entities}.
\newblock In \emph{Proceedings of the IEEE/CVF Conference on Computer Vision and Pattern Recognition Workshops}, pages 241--250, 2025.
\newblock \href{https://openaccess.thecvf.com/content/CVPR2025W/MULA2025/html/Vongala_Compositional_Image-Text_Matching_and_Retrieval_by_Grounding_Entities_CVPRW_2025_paper.html}{Publisher version}.

\bibitem[Wei et~al.(2026)Wei, Zhu, Cao, Yang, and Song]{FlowCLIP}
Minghong Wei, Enguang Zhu, Pu Cao, Lu Yang, and Qing Song.
\newblock {Flow-CLIP: Image-Conditioned Residual Scoring for Compositional Image--Text Matching}.
\newblock Preprint, \href{https://arxiv.org/abs/2610.21937v1}{arXiv:2610.21937v1}, 2026.

\bibitem[Yuksekgonul et~al.(2023)Yuksekgonul, Bianchi, Kalluri, Jurafsky, and Zou]{ARO}
Mert Yuksekgonul, Federico Bianchi, Pratyusha Kalluri, Dan Jurafsky, and James Zou.
\newblock {When and why vision-language models behave like bags-of-words, and what to do about it?}
\newblock In \emph{International Conference on Learning Representations}, 2023.
\newblock \href{https://openreview.net/forum?id=KRLUvxh8uaX}{Publisher version}.

\bibitem[Zeng et~al.(2024)Zeng, Huang, Zhang, Jie, Chai, and Wang]{GroundingChallenges}
Yunan Zeng, Yan Huang, Jinjin Zhang, Zequn Jie, Zhenhua Chai, and Liang Wang.
\newblock {Investigating Compositional Challenges in Vision-Language Models for Visual Grounding}.
\newblock In \emph{Proceedings of the IEEE/CVF Conference on Computer Vision and Pattern Recognition}, pages 14141--14151, 2024.
\newblock \href{https://openaccess.thecvf.com/content/CVPR2024/html/Zeng_Investigating_Compositional_Challenges_in_Vision-Language_Models_for_Visual_Grounding_CVPR_2024_paper.html}{Publisher version}.

\bibitem[Zhai et~al.(2023)Zhai, Mustafa, Kolesnikov, and Beyer]{siglip2023}
Xiaohua Zhai, Basil Mustafa, Alexander Kolesnikov, and Lucas Beyer.
\newblock {Sigmoid Loss for Language Image Pre-Training}.
\newblock In \emph{Proceedings of the IEEE/CVF International Conference on Computer Vision}, pages 11975--11986, 2023.
\newblock \href{https://openaccess.thecvf.com/content/ICCV2023/html/Zhai_Sigmoid_Loss_for_Language_Image_Pre-Training_ICCV_2023_paper.html}{Publisher version}.

\bibitem[Zhang et~al.(2025)Zhang, Chen, Deng, and Shen]{ABE-CLIP}
Qi Zhang, Yuxu Chen, Lei Deng, and Lili Shen.
\newblock {ABE-CLIP: Training-Free Attribute Binding Enhancement for Compositional Image-Text Matching}.
\newblock Preprint, \href{https://arxiv.org/abs/2512.17178v1}{arXiv:2512.17178v1}, 2025.

\bibitem[Zheng et~al.(2024)Zheng, Zhang, Kembhavi, and Krishna]{IteratedLearning}
Chenhao Zheng, Jieyu Zhang, Aniruddha Kembhavi, and Ranjay Krishna.
\newblock {Iterated Learning Improves Compositionality in Large Vision-Language Models}.
\newblock In \emph{Proceedings of the IEEE/CVF Conference on Computer Vision and Pattern Recognition}, pages 13785--13795, 2024.
\newblock \href{https://openaccess.thecvf.com/content/CVPR2024/html/Zheng_Iterated_Learning_Improves_Compositionality_in_Large_Vision-Language_Models_CVPR_2024_paper.html}{Publisher version}.

\end{thebibliography}
\end{document}